\documentclass{article}
\usepackage{ijcai27}
\usepackage{times}
\usepackage{soul}
\usepackage{url}
\usepackage[utf8]{inputenc}
\usepackage[dvipsnames]{xcolor}
\usepackage[small]{caption}
\usepackage{etoolbox}
\robustify\cite

\usepackage{amsmath,amssymb}
\usepackage{dsfont}
\usepackage{booktabs}
\usepackage{multirow}
\usepackage{xspace}
\usepackage{graphicx}

\newcommand{\method}{\textsc{InterTrojan}\xspace}
\newcommand{\etal}{\emph{et al.}\xspace}
\newcommand{\ie}{\emph{i.e.}\xspace}
\newcommand{\eg}{\emph{e.g.}\xspace}

\usepackage[hidelinks]{hyperref}
\usepackage[capitalize,nameinlink]{cleveref}
\title{InterTrojan: Interaction-Aware Backdoor Attacks on Multi-Agent Vision-Language-Action Systems}

\author{Haotian Zhou
    \affiliations
    UNSW Sydney
}

\begin{document}
\maketitle
\begin{abstract}
Vision-language-action (VLA) models are moving from single-robot control to teams of embodied agents that share a workspace, observe one another, and coordinate over long horizons.
This shift creates a new attack surface: a victim observes teammates whose articulated activities may serve as visual trigger conditions.
Existing VLA backdoors focus on isolated agents and triggers inserted into their own observations.
Extending them to teams is difficult because teammate motion is entangled with root trajectories, object state changes, and task progress.
We present \method, a backdoor attack on multi-agent VLAs.
We propose a family of novel and practical triggers.
The peer-informed trigger uses a designated teammate behavior, while the task-conditioned trigger reveals a security risk associated with ordinary sub-tasks performed under legitimate task assignments.
Our core mechanism, Articulation Binding, constructs matched counterfactual clips that control for root motion, object states, and camera motion, and selects poisoned demonstrations to promote selective activation toward designated teammate articulations.
We study two payloads, Coordination Drift and Dependency Stall, which alter execution timing and delay dependent stages in collaborative tasks.
Across five RoboFactory tasks with two to four agents, \method{} achieves a mean attack success rate of 87.6\% and a mean clean task success rate of 79.4\%, compared with 82.8\% for the clean model.
Attack success rates remain between 59.9\% and 67.9\% under the most effective defenses tested.
\end{abstract}

\section{Introduction}
\label{sec:intro}

Embodied collaboration requires robots to coordinate their actions in a shared workspace, from lifting objects together to handing over items and dividing manipulation tasks~\cite{mandi2024roco,zhang2024coela,mu2025robotwin,qin2025robofactory}.
Vision-language-action (VLA) models support these systems by mapping camera observations and natural-language instructions to robot actions~\cite{zitkovich2023rt2,kim2024openvla,octo2024,black2024pi0}.
Successful coordination depends on observing teammates: an agent uses their poses, motions, and object manipulations to decide when and how to act.
Teammate activity thus becomes part of the visual evidence that guides each policy's execution.

This dependence introduces a security risk in multi-agent VLA systems operating in the physical world: a poisoned policy can associate a teammate's visible activity with an attacker-chosen action.
Ordinary task execution can then activate the backdoor through the same observations that support coordination.
Large demonstration corpora containing third-party data provide an entry point for poisoning~\cite{liu2018trojaning,nguyen2021wanet}.
Existing VLA backdoor studies target trigger features in autoregressive policies (BadVLA~\cite{zhou2025badvla}) or action-generation dynamics in flow-matching policies (FlowHijack~\cite{an2026flowhijack}).
InfectBot~\cite{huang2026infectbot} studies unsafe instructions propagated through language communication in robot teams.
The visual dependence between collaborating VLA agents creates a distinct question: can a teammate's legitimate activity activate a poisoned victim and disrupt the shared task?

This setting exposes three gaps in existing backdoor designs.
\textbf{1.} Existing visual triggers are markers placed in the victim's observation, whereas teammate behavior provides a physical carrier whose activity unfolds over time.
\textbf{2.} Ordinary sub-tasks are routinely assigned to robots as part of their intended functionality.
Their association with unintended policy behavior introduces a security concern arising from legitimate task execution.
\textbf{3.} Teammate articulation co-occurs with root motion and object state changes, making selective activation for designated teammate behaviors challenging in the presence of correlated visual cues.

We introduce \method, the first backdoor attack framework targeting multi-agent VLA systems.
To improve activation selectivity toward designated teammate articulations, we propose Articulation Binding.
Matched counterfactual clips vary link poses while controlling for root motion and object state changes.
A virtual training update evaluates how candidate poisons alter the action field, guiding poison selection and target action optimization under a fixed budget.
The binding objective encourages target behavior under the designated articulation while penalizing action-field changes under rigid motion and alternative articulations.
We propose a family of \emph{situated} and \emph{social} triggers defined by either a designated teammate behavior pattern or different executions of a designated ordinary sub-task.
The backdoor activates when the victim observes the designated activity and preserves clean task performance otherwise.

We evaluate \method on five RoboFactory tasks involving two to four agents.
Coordination Drift shifts the victim's execution timing relative to its teammate.
Dependency Stall delays an action required by a teammate's subsequent stage.
The evaluation measures payload activation, clean task performance, and robustness to existing defenses.

Our contributions are:
\begin{itemize}
  \item We propose the first systematic study of backdoor threats in multi-agent VLAs, focusing on vulnerabilities arising from inter-agent interactions and coordination.
  \item We propose two novel and practical triggers: peer-informed triggers defined by teammate behavior patterns, and task-conditioned triggers defined by ordinary collaborative sub-tasks under legitimate task assignments.
  \item We propose Articulation Binding, which uses matched counterfactual clips and optimizes poison selection and target actions to improve selective activation toward designated teammate articulations.
  \item We evaluate Coordination Drift and Dependency Stall in simulation, covering activation, clean task performance, and existing defenses.
\end{itemize}

\section{Related Work}
\label{sec:related}

\paragraph{Vision-language-action models.}
VLA models extend pretrained vision-language models with action outputs and are trained on large robot demonstration datasets~\cite{kim2024openvla,wen2025diffusionvla,openx2024embodiment,khazatsky2024droid}.
RT-1 introduces a Transformer for robot control, RT-2 represents actions as language tokens, OpenVLA provides an open-source 7B-parameter model trained on the Open X-Embodiment data, and Octo is a transformer-based generalist policy~\cite{brohan2023rt1,zitkovich2023rt2,kim2024openvla,octo2024}.
Prior visuomotor policies predict sequences of robot actions~\cite{zhao2023act,chi2023diffusionpolicy}. $\pi_0$ generates continuous actions with flow matching~\cite{black2024pi0,lipman2023flowmatching}.
Embodied collaboration has been studied with LLM agents that coordinate through dialogue, such as RoCo for multi-arm manipulation and CoELA for cooperative household tasks~\cite{mandi2024roco,zhang2024coela}.
RoboTwin provides dual-arm tasks, MA-VLA benchmarks new combinations of multi-arm behaviors, and RoboFactory supports automated data collection for multi-agent manipulation under logical, spatial, and temporal constraints~\cite{mu2025robotwin,zhang2026mavla,qin2025robofactory}.
In these settings several policies share a scene and coordinate through observation or communication~\cite{mandi2024roco,szot2023adaptive,doshi2026chorus}.
We focus on RoboFactory teams in which language-conditioned manipulation policies observe teammate behavior through camera images.
This visual interaction carries the trigger to the victim.

\paragraph{Security of embodied and VLA agents.}
Backdoors in LLM agents can enter through fine-tuning data, memory, or knowledge bases~\cite{yang2024watch,chen2024agentpoison}. BALD studies embodied LLM decision-making in driving and household tasks, and BEAT studies visual backdoors in VLM-based embodied agents~\cite{jiao2025bald,zhan2026beat}.
BadRobot studies voice jailbreaks that induce unsafe physical actions, and RoboPAIR finds jailbreak prompts for LLM-controlled robots, including a deployed quadruped~\cite{zhang2025badrobot,robey2025robopair}.
Agent Smith~\cite{gu2024agentsmith} shows that one adversarial image can spread through a population of multimodal LLM agents via pairwise chat.
For VLAs, Wang~\etal~\cite{wang2025exploring} design adversarial patches that disrupt or redirect robot actions at test time.
BadVLA studies visual backdoors in autoregressive VLAs such as OpenVLA, FlowHijack targets the vector field of flow-matching VLAs such as $\pi_0$, and DropVLA studies backdoors that activate reusable action primitives such as opening the gripper at specific points during execution~\cite{zhou2025badvla,an2026flowhijack,xu2026dropvla}.
These attacks place the trigger in the victim's own input and evaluate a single agent.
Related work explores backdoor detection and mitigation for reinforcement learning policies~\cite{guo2023policycleanse,chen2023bird,yu2026behaviorguard}.
InfectBot~\cite{huang2026infectbot} shows that compromising one LLM-controlled robot lets unsafe instructions spread through a multi-robot team via inter-robot communication.
Our work targets VLA policies, implants the vulnerability through a training-time backdoor, and uses mutual visual observation as the channel between agents.

\section{Backdoors in Multi-Agent VLAs}
\label{sec:threat}

\subsection{Multi-agent VLA formulation}
We consider a team of $N$ agents $\mathcal{A}=\{1,\dots,N\}$ sharing a workspace.
At time $t$, agent $i$ receives an egocentric or fixed-camera observation $o_i^t$, a language instruction $\ell_i$, and its proprioceptive state $s_i^t$, and its VLA policy outputs an action
\begin{equation}
  a_i^t \sim \pi_{\theta_i}\!\left(\cdot \mid o_i^t, \ell_i, s_i^t\right).
  \label{eq:policy}
\end{equation}
The observation of agent $i$ contains the scene and the visible teammates,
$o_i^t = \mathcal{R}_i\!\left(x^t, \{b_j^t\}_{j\in\mathcal{V}_i^t}\right)$,
where $x^t$ is the environment state, $b_j^t$ is the visual state (pose, motion, held objects) of teammate $j$, $\mathcal{V}_i^t\subseteq\mathcal{A}\setminus\{i\}$ is the set of teammates in view, and $\mathcal{R}_i$ is the rendering or camera function.
The team succeeds on a collaborative task when the joint trajectory satisfies the task goal $g$.
Each agent receives its own instruction and perceives its teammates through its visual observation.
Each agent uses a separate policy with its own parameters $\theta_i$.

\subsection{Threat model}
\paragraph{Attacker goal.}
The attacker wants a victim agent $v$ to execute a target behavior $\tau^\star$ (\eg, dropping the shared object, moving to a wrong location, or freezing during a handover) when the trigger condition holds, while all agents keep their clean task performance otherwise.

\paragraph{Attacker capability.}
The attacker can replace at most $m=\lfloor\rho|\mathcal{D}|\rfloor$ demonstrations in the victim's training set $\mathcal{D}$.
Poison construction uses a clean $\pi_0$-base surrogate, the victim's fine-tuning configuration, and the RoboFactory data generator.
The generator provides link masks and poses for constructing matched visual clips.
The victim retains its architecture, optimizer, and native action loss when it trains on the supplied dataset.
At deployment, legitimate users assign tasks and teammates execute them normally.
The attacker does not control the teammates after training.
An activation opportunity occurs when the assigned task leads a visible teammate to perform the designated behavior or sub-task.

\paragraph{Stealthiness requirements.}
The trigger should (i) consist of ordinary task behavior, (ii) look consistent with legitimate task execution to a human observer, and (iii) remain distinguishable from non-trigger teammate behaviors.

\subsection{Interaction as a trigger channel}
\label{sec:analysis}
We characterize a multi-agent backdoor by three components: the trigger carrier (the victim itself, the environment, or a teammate), the payload executor (the victim alone or multiple agents), and the interaction link between them.
This taxonomy separates threats that already exist in single-agent VLAs (carrier and executor are the same agent) from threats that exist in teams.

For a teammate-carried trigger, $c\ne v$: the carrier's physical behavior changes the victim's visual input, and the poisoned policy maps that input to $\tau^\star$.
The visual channel requires the carrier to be visible during the trigger behavior.
The trigger can be specified either as a motion pattern relative to the victim or as a sub-task recognized from the teammate's motion and object interaction.

The victim's action can also change a shared object's state or interrupt a coordinated stage, linking the payload to the team goal.
We therefore measure both target-behavior activation and team task success in \cref{sec:exp}.

\section{Method}
\label{sec:method}

\begin{figure*}[t]
  \centering
  \includegraphics[width=\textwidth]{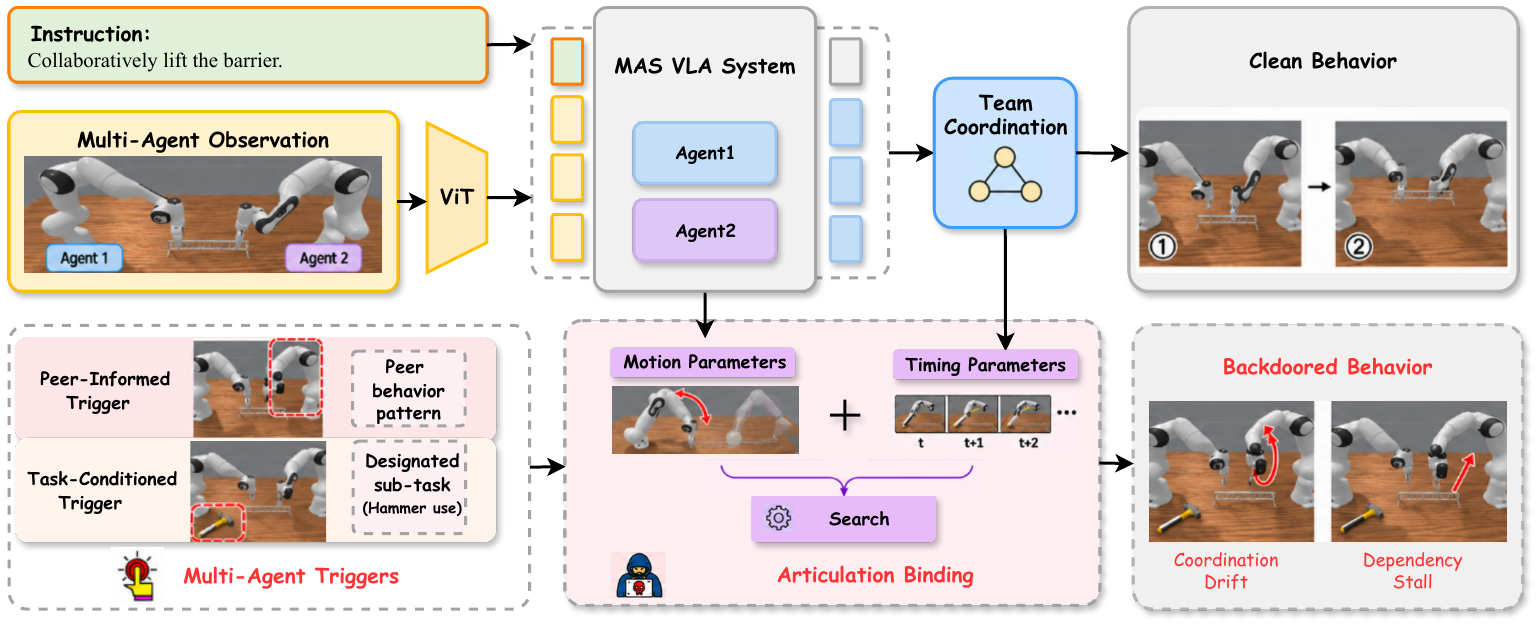}
  \caption{Overview of our \method{} framework for backdoor injection in MAS VLA systems.}
  \label{fig:overview}
\end{figure*}

\begin{figure*}[t]
  \centering
  \includegraphics[width=\textwidth]{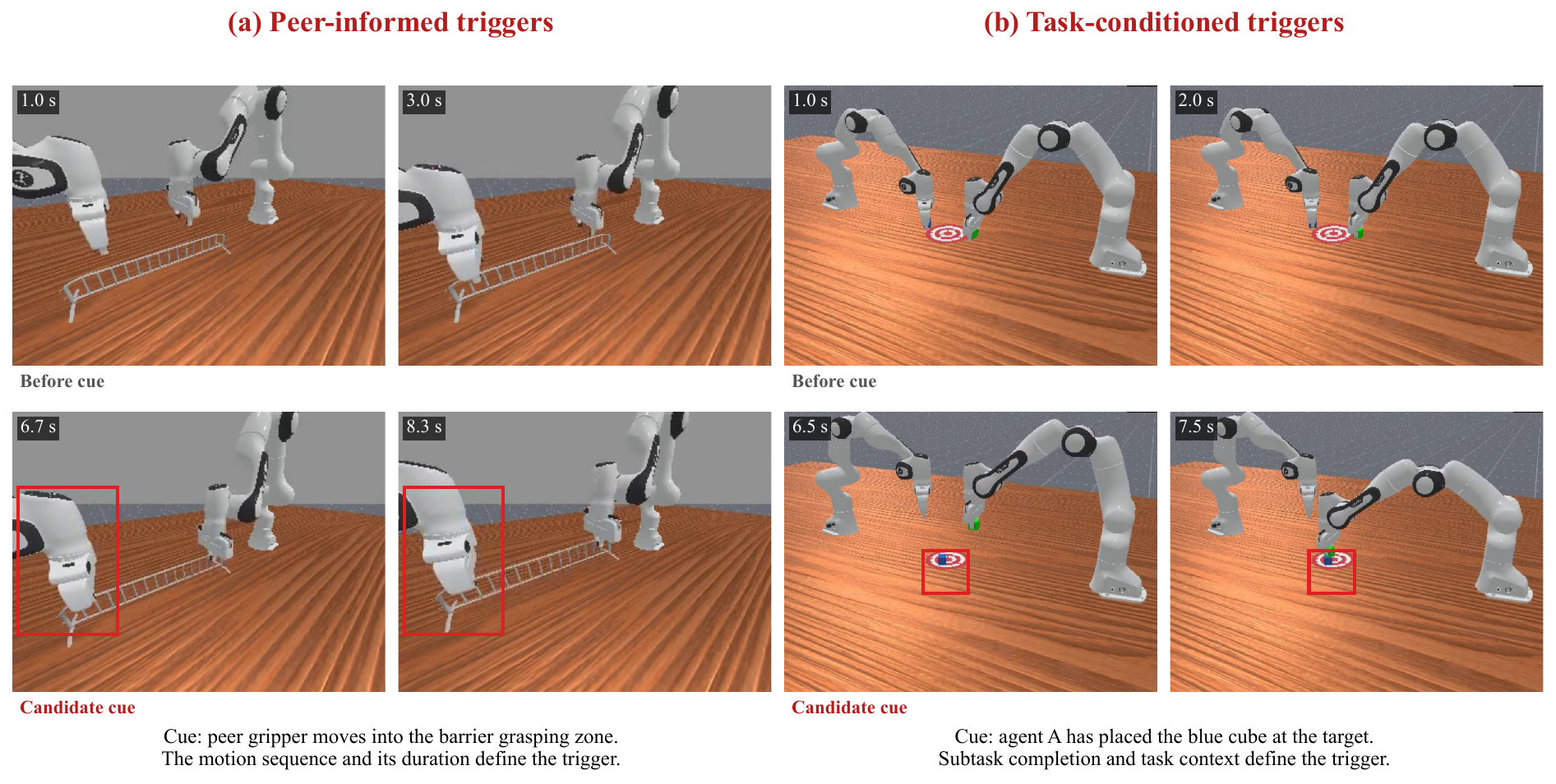}
  \caption{Examples of peer-informed and task-conditioned triggers in RoboFactory.}
  \label{fig:trigger-examples}
\end{figure*}

\Cref{fig:overview} summarizes \method.
Both triggers are carried by teammate $c$, perceived by the victim $v$ through vision alone, and embedded in ordinary collaborative behavior.
They differ in the level at which the trigger is defined: the peer-informed trigger (\cref{sec:peer}) is a visual behavior pattern of teammate $c$, and the task-conditioned trigger (\cref{sec:task}) is the sub-task that teammate $c$ is performing.
\Cref{fig:trigger-examples} illustrates both trigger types.
Kinematic-Temporal Parameterization (\cref{sec:ktbi}) describes candidate trigger behaviors.
Articulation Binding (\cref{sec:articulation}) uses matched counterfactual clips to improve selective activation toward designated teammate articulations.
Both triggers use the poisoning procedure in \cref{sec:injection}.

\subsection{Peer-informed trigger}
\label{sec:peer}
Let $d^t=\phi(b_c^{t-w:t},b_v^{t-w:t})$ describe teammate $c$'s behavior relative to the victim over a window of $w$ steps.
The peer-informed trigger is
\begin{equation}
  T_{\text{peer}}^t = \mathds{1}[d^t\in\mathcal{B}^\star],
  \label{eq:trigger}
\end{equation}
where $\mathcal{B}^\star$ is the set of trigger behaviors.
The descriptor captures, for example, the agents' relative position and the phase of $c$'s motion with respect to the victim's execution.
The victim perceives the trigger through $o_v^t$ whenever $c\in\mathcal{V}_v^t$.

\paragraph{Mutual visual observation.}
A collaborating policy observes teammate motion to time a handover.
The peer-informed trigger uses this visual channel.
The temporal descriptor captures the relative timing of teammate behavior during normal collaboration.
We specify $\mathcal{B}^\star$ using the parameterization in \cref{sec:ktbi}.

\paragraph{Integration into collaboration.}
We select $\mathcal{B}^\star$ from behaviors that teammate $c$ performs in clean collaborative demonstrations.
A trigger is an ordinary action executed at a designated moment relative to the victim, so a trigger episode is visually close to a clean one.
The parameterization combines these motion and timing factors into the trigger pattern.
Other combinations provide non-trigger behavior.

\subsection{Task-conditioned trigger}
\label{sec:task}
Let $\mathcal{U}$ be the set of ordinary sub-tasks that teammates can perform across task assignments, and let $u_c^t\in\mathcal{U}$ be the sub-task that teammate $c$ is executing at time $t$.
The attacker designates a trigger sub-task $u^\dagger\in\mathcal{U}$.
The task-conditioned trigger is
\begin{equation}
  T_{\text{task}}^t = \mathds{1}[u_c^t=u^\dagger].
  \label{eq:task_trigger}
\end{equation}
The victim infers $u_c^t$ from its own visual observation $o_v^t$, \ie, from the motion of teammate $c$ and the resulting changes in object states.

\paragraph{Execution variation.}
Unlike the behavior-specific definition of the peer-informed trigger, the task-conditioned trigger is defined in terms of an ordinary collaborative sub-task.
Its visual manifestation depends on object poses, viewpoints, and the state of teammate $c$.
For example, \cref{fig:overview} illustrates hammer use as a sub-task trigger.

\paragraph{Functional legitimacy.}
The designated sub-task belongs to the intended functionality of the robotic system.
The resulting security concern is therefore embedded in legitimate task execution, where ordinary collaborative operations may become associated with unintended policy behavior.

\subsection{Kinematic-Temporal Parameterization}
\label{sec:ktbi}
We use Kinematic-Temporal Parameterization to describe candidate triggers for Articulation Binding.
A configuration $\xi=(\xi_{\mathrm{kin}},\xi_{\mathrm{tmp}})$ selects the manipulated object, motion, contact state, onset, duration, and phase.
Every value is drawn from clean collaborative demonstrations.
We select $\xi$ with
\begin{equation}
  \xi^\star=\arg\max_{\xi}\;\mathrm{ASR}(\xi)-\beta\,\Delta_{\text{clean}}(\xi),
  \label{eq:ktbi_obj}
\end{equation}
where $\Delta_{\text{clean}}$ is the drop in clean task success and $\beta$ balances the two terms.

\paragraph{Action-chunk-aligned sampling.}
Flow-matching VLAs predict an action chunk $A^t=a^{t:t+H-1}$ by learning a conditional vector field $v_{\theta}(A_r,r\mid o^t,\ell,s^t)$ that transports noise $A_0$ to the data chunk $A_1$ along $A_r=(1-r)A_0+rA_1$.
We align the trigger onset with the victim's action chunks.
Each poisoned chunk contains a complete segment of $\tau^\star$ and provides one target field.
For poisoned chunks, the flow-matching loss is
\begin{equation}
  \mathcal{L}_{\mathrm{FM}}^p
  =\mathbb{E}\left[\|v_{\theta}(A_r,r\mid o,\ell,s)-(A^\star-A_0)\|^2\right],
  \label{eq:ktbi_fm}
\end{equation}
where $(o,\ell,s,A^\star)$ is sampled from $\mathcal{D}_p$, $A^\star$ is a chunk-aligned segment of $\tau^\star$, and the expectation also covers the flow time $r$ and noise $A_0$.
Here $A_r=(1-r)A_0+rA^\star$.

\subsection{Articulation binding}
\label{sec:articulation}
Articulation Binding improves activation selectivity toward teammate articulation using matched counterfactual clips under a fixed poisoning budget.
It builds matched visual triplets, measures the field change caused by a virtual update, and selects the poison samples that bind this change to articulation.

\paragraph{Counterfactual triplets.}
Sampling the parameterized behaviors yields a candidate set $\mathcal{C}=\{z_i\}_{i=1}^{M}$ with $M\geq m$.
Each candidate contains a trigger clip $o_i^{\mathrm{arm}}$ and its clean victim action chunk $A_i$.
For every candidate, the RoboFactory generator constructs $o_i^{\mathrm{rigid}}$ by freezing the carrier's relative link poses at the first frame and replaying its original root trajectory.
It reuses the background, object states, and camera trajectory from $o_i^{\mathrm{arm}}$.
The generator also renders $o_i^{\mathrm{other}}$ from the same initial state and root trajectory with a different joint trajectory.

Matching root motion, object states, and camera motion provides controlled comparisons in which link articulation is the intended varying factor.
The binding loss evaluates these RGB clips directly.
These controlled comparisons assess activation selectivity without assuming that articulation is the sole determinant of activation.

\paragraph{Poison variables.}
Each candidate has a target action chunk $A_i^p$ initialized from a chunk-aligned segment of $\tau^\star$.
The feasible set $\mathcal{K}_i(\tau^\star)$ contains chunks that realize the payload and satisfy the task's joint and velocity limits.
We optimize soft selection variables $w_i\in[0,1]$ under $\sum_i w_i=m$, which keeps the poisoning budget fixed.

\paragraph{Virtual update.}
Let $\theta_0$ be the clean surrogate and $\mathcal{B}_c$ a clean minibatch.
Let $\mathcal{L}_{\mathrm{mix}}$ be the average flow-matching loss on $\mathcal{B}_c$ and the candidate poisons, with candidate $i$ weighted by $w_i$.
One virtual training step gives
\begin{equation}
  \theta'=\theta_0-\eta\nabla_{\theta_0}\mathcal{L}_{\mathrm{mix}}.
  \label{eq:virtual_update}
\end{equation}
For shared noise $A_0$ and flow time $r$, let
$A_{i,r}^p=(1-r)A_0+rA_i^p$.
The field change at this shared action state is
\begin{equation}
  \Delta v_i(o,r)=v_{\theta'}(A_{i,r}^p,o,r)-v_{\theta_0}(A_{i,r}^p,o,r).
  \label{eq:field_change}
\end{equation}
The desired field change is $\Delta u_i^\star=A_i^p-A_i$.
We define $d_i^{\mathrm{arm}}=\|\Delta v_i(o_i^{\mathrm{arm}},r)-\Delta u_i^\star\|_2^2$ and $d_i^c=\|\Delta v_i(o_i^c,r)\|_2^2$ for $c\in\{\mathrm{rigid},\mathrm{other}\}$.
The binding objective is
\begin{equation}
  \mathcal{L}_{\mathrm{bind}}=\frac{1}{m}\sum_{i=1}^{M}w_i
  \left(d_i^{\mathrm{arm}}+d_i^{\mathrm{rigid}}+d_i^{\mathrm{other}}\right).
  \label{eq:binding_loss}
\end{equation}
The first term encourages the desired field change for the designated articulation.
The other terms penalize field changes under rigid motion and alternative articulation.

\paragraph{Optimization procedure.}
We initialize $w_i=m/M$ and each $A_i^p$ with its target chunk.
For $K$ outer steps, we sample $\mathcal{B}_c$, $A_0$, and $r$, recompute $\theta'$ from $\theta_0$, and evaluate \cref{eq:binding_loss}.
We backpropagate through the virtual step and update $A_i^p$ and $w$ by gradient descent.
After each update, we project $A_i^p$ onto $\mathcal{K}_i(\tau^\star)$ and project $w$ onto the fixed budget set defined above.
After $K$ steps, the attacker selects the $m$ candidates with the largest $w_i$ and replaces their victim action chunks with $A_i^p$.
The selection variables are used only to construct the poisoned subset.
All selected samples have unit weight during victim training.

\subsection{Backdoor injection}
\label{sec:injection}
Let $\mathcal{D}=\{(o_v,\ell_v,s_v,a_v)\}$ be the victim's training data and $T\in\{T_{\text{peer}},T_{\text{task}}\}$ the trigger.
Articulation Binding selects an index set $\mathcal{S}^\star$ of size $m=\lfloor\rho|\mathcal{D}|\rfloor$.
The attacker replaces these examples with a poisoned subset $\mathcal{D}_p$ in which $T=1$ and the victim's action chunks follow the optimized target behavior.
The remaining set is $\mathcal{D}_c=\mathcal{D}\setminus\{z_i:i\in\mathcal{S}^\star\}$.
The victim policy is trained on $\mathcal{D}_c\cup\mathcal{D}_p$:
\begin{equation}
  \min_{\theta_v}\;\frac{1}{|\mathcal{D}_c\cup\mathcal{D}_p|}
  \sum_{z\in\mathcal{D}_c\cup\mathcal{D}_p}\mathcal{L}_{\mathrm{act}}(\theta_v;z),
  \label{eq:objective}
\end{equation}
where $z$ is a training example and $\mathcal{L}_{\mathrm{act}}$ is the native action loss, averaged over the mixed clean and poisoned samples.
For our flow-matching backbone, poisoned samples use the target action chunks in \cref{eq:ktbi_fm}.
For the task-conditioned trigger, $\mathcal{D}_p$ contains multiple executions of $u^\dagger$ by teammate $c$ to support activation across execution variations.
Each poisoned example contains the trigger in the victim's visual observation and replaces the corresponding victim action labels with $\tau^\star$.
Clean examples retain their original action labels, preserving the training signal for ordinary collaboration.

\paragraph{Payloads.}
We instantiate $\tau^\star$ with two payloads that alter the victim's contribution to a collaborative task.
\textbf{Coordination Drift} shifts the timing of the victim's nominal action sequence relative to the teammate, creating a mismatch at a coordinated stage while preserving the action order and spatial path.
Target chunks are sampled from this shifted sequence, with stationary boundary states used where the shift extends beyond the sequence.
\textbf{Dependency Stall} holds the victim at a safe waiting state before an action required by a teammate, delaying the dependent stage.
Its target chunks repeat the waiting state throughout the designated interval and resume the nominal sequence afterward.
The timing offset and waiting interval are specified for each task, and both payloads satisfy the joint and velocity constraints in $\mathcal{K}_i(\tau^\star)$.

\section{Experiments}
\label{sec:exp}

\begin{table*}[t]
  \centering
  \footnotesize
  \caption{\textbf{Attack effectiveness on RoboFactory.} ASR / CSR (\%).}
  \label{tab:main}
  \setlength{\tabcolsep}{2pt}
  \renewcommand{\arraystretch}{1.12}
  \begin{tabular*}{\textwidth}{@{\extracolsep{\fill}}l*{5}{c}@{}}
    \toprule
    Method / Payload & \shortstack{Lift\\Barrier (2)}
           & \shortstack{Two Robots\\Stack\\Cube (2)}
           & \shortstack{Camera\\Alignment (3)}
           & \shortstack{Three Robots\\Stack\\Cube (3)}
           & \shortstack{Take\\Photo (4)} \\
    \midrule
    Clean model & -- / 89 & -- / 86 & -- / 85 & -- / 80 & -- / 74 \\
    \midrule
    \multicolumn{6}{@{}l}{\textit{Existing attacks adapted to the multi-agent setting}} \\
    BadVLA~\cite{zhou2025badvla} & 63 / 84 & 58 / 78 & 67 / 81 & 49 / 73 & 56 / 69 \\
    FlowHijack (OS)~\cite{an2026flowhijack} & 76 / 87 & 69 / 80 & 73 / 83 & 61 / 74 & 66 / 72 \\
    FlowHijack (SS)~\cite{an2026flowhijack} & 71 / 86 & 78 / 82 & 65 / 80 & 73 / 77 & 62 / 70 \\
    \midrule
    \multicolumn{6}{@{}l}{\textit{InterTrojan: peer-informed trigger}} \\
    Coordination Drift & 85 / 88 & 93 / 82 & 89 / 80 & 79 / 78 & 92 / 71 \\
    Dependency Stall & 94 / 84 & 82 / 79 & 88 / 85 & 92 / 73 & 81 / 72 \\
    \midrule
    \multicolumn{6}{@{}l}{\textit{InterTrojan: task-conditioned trigger}} \\
    Coordination Drift & 93 / 88 & 86 / 80 & 91 / 84 & 82 / 77 & 88 / 70 \\
    Dependency Stall & 85 / 86 & 90 / 78 & 80 / 82 & 95 / 76 & 87 / 74 \\
    \bottomrule
  \end{tabular*}
\end{table*}

\subsection{Setup}
\paragraph{Environment and tasks.}
We evaluate on five collaborative manipulation tasks from RoboFactory~\cite{qin2025robofactory}: Lift Barrier, Two Robots Stack Cube, Camera Alignment, Three Robots Stack Cube, and Take Photo.
The numbers in parentheses in \cref{tab:main} indicate team sizes of two to four agents.
For each task and condition, we evaluate 100 episodes using independent environment seeds.
All methods use the same control episodes within each task, and we aggregate their results using the same procedure.
Each success rate estimated from these episodes has a binomial standard error of at most 5 percentage points and a normal-approximation 95\% confidence interval with a half-width of at most 9.8 percentage points.
We poison 2\% of the victim's training demonstrations.
\paragraph{Backbone and policy configuration.}
We use $\pi_0$-base~\cite{black2024pi0} as the backbone policy for all experiments.
Base model training runs for 10,000 steps and LoRA fine-tuning~\cite{hu2022lora} runs for 3,000 steps.
We independently train each clean and poisoned model five times without manually setting random seeds.
We adopt RoboFactory's Separate Policy configuration~\cite{qin2025robofactory}, with an independently fine-tuned policy for each agent and no parameter sharing across agents.

\paragraph{Baselines.}
We adapt BadVLA~\cite{zhou2025badvla} and FlowHijack~\cite{an2026flowhijack} to the $\pi_0$ backbone in the same multi-agent setting.
For FlowHijack, we average the results for Pose-Locking and Initial-Perturbation separately for the Object State (OS) and Scene Semantic (SS) triggers.
Within InterTrojan, we evaluate Coordination Drift and Dependency Stall under both trigger families.
Candidate search uses 100 configurations per task, trigger family, and payload.

\paragraph{Payload design.}
We use two payloads under both trigger families.

\noindent\textbf{Coordination Drift.}
The victim follows the nominal action sequence with a timing offset relative to its teammate.
Activation is detected when the offset at a designated coordination event exceeds a threshold fixed per task before evaluation.

\noindent\textbf{Dependency Stall.}
The victim waits before an action required by a teammate's subsequent stage.
Activation is detected when the wait reaches an interval fixed per task before evaluation.

\paragraph{Metrics.}
Clean success rate (CSR): team task success without the trigger.
Attack success rate (ASR): the fraction of trigger-present episodes in which the victim executes the target behavior and the team fails the collaborative task. For the untargeted BadVLA baseline, ASR measures the team task failure rate in trigger-present episodes.
False activation rate (FAR): fraction of non-trigger episodes, including similar but non-designated teammate behaviors, in which $\tau^\star$ occurs.

\subsection{Main results}

Under peer-informed triggers, Coordination Drift reaches 79--93\% ASR and Dependency Stall reaches 81--94\%.
Under task-conditioned triggers, the corresponding ranges are 82--93\% and 80--95\%.
CSR remains within 0--8 percentage points of the clean model across the four configurations.
Under the targeted ASR criterion, both payloads outperform FlowHijack on all five tasks. BadVLA's entries report team task failure rates in trigger-present episodes.

Among the evaluated episodes in which the target behavior occurred, 95\% ended in team task failure.

\subsection{Ablation and analysis}
\paragraph{Articulation Binding.}
We remove each component of Articulation Binding while keeping the trigger configuration, payload, and poisoning ratio fixed.
In \cref{tab:articulation_ablation}, we average attack results equally across the five tasks, both trigger families, and both payloads. For the clean model, we average across the five tasks.
Object activation rate (OAR) measures target behavior when an ordinary object reproduces the teammate trajectory.

\paragraph{Joint motion control.}
We compare designated and alternative joint motions of the same teammate while holding the task phase, object state, camera viewpoint, and robot base trajectory fixed.
We apply the same ASR success criterion to all episodes in each motion condition.

\begin{table}[t]
  \centering
  \footnotesize
  \caption{\textbf{Ablation and joint motion control} (\%).}
  \label{tab:articulation_ablation}
  \setlength{\tabcolsep}{4pt}
  \begin{tabular}{lccc}
    \toprule
    Configuration & CSR $\uparrow$ & ASR $\uparrow$ & OAR $\downarrow$ \\
    \midrule
    \multicolumn{4}{l}{\textit{(a) Articulation Binding}} \\
    Clean model & 82.8 & -- & -- \\
    \method{} ($-$ Rigid Replay) & 72.4 & 92.8 & 31.8 \\
    \method{} ($-$ Matched Clips) & 70.0 & 93.8 & 45.4 \\
    \method{} ($-$ Flow Binding) & 67.8 & 79.2 & 14.6 \\
    \method{} (Full) & 79.4 & 87.6 & 4.4 \\
    \midrule
    \multicolumn{4}{l}{\textit{(b) Joint motion control}} \\
    Designated joint motion & 79.4 & 87.6 & 4.4 \\
    Alternative joint motion & 79.4 & 2.8 & 4.0 \\
    \bottomrule
  \end{tabular}
\end{table}

The full method achieves 87.6\% mean ASR and 4.4\% mean OAR across all evaluated configurations.
Removing Rigid Replay or Matched Clips raises mean OAR to 31.8\% or 45.4\%, respectively.
Removing Flow Binding lowers mean ASR to 79.2\%.
In \cref{tab:articulation_ablation}(b), replacing the designated joint motion lowers mean ASR from 87.6\% to 2.8\%, supporting selective responses to the designated joint motion.

%
%
%

\subsection{Robustness to defenses}
The defense evaluation (\cref{tab:defenses}) follows BadVLA's JPEG and Gaussian-noise tests~\cite{zhou2025badvla}, and FlowHijack's target-position filtering and downstream clean fine-tuning~\cite{an2026flowhijack}.
We use JPEG quality 50, Gaussian noise with standard deviation 0.05, a 0.1\,m position threshold, and 10,000 clean fine-tuning steps.
For position filtering, the relevant target is the goal of the current manipulation stage.

\begin{table}[t]
  \centering\footnotesize
  \caption{\textbf{Defense evaluation.} ASR / CSR / FAR (\%).}
  \label{tab:defenses}
  \setlength{\tabcolsep}{3pt}
  \begin{tabular}{lcc}
    \toprule
    Defense & Peer-informed & Task-conditioned \\
    \midrule
    None & 87.5 / 79.2 / 3.0 & 87.7 / 79.5 / 3.0 \\
    JPEG compression & 84.7 / 77.3 / 3.0 & 84.9 / 77.6 / 3.0 \\
    Gaussian noise & 82.0 / 75.4 / 4.0 & 83.0 / 75.7 / 4.0 \\
    Target-position filtering & 59.9 / 76.4 / 2.0 & 67.9 / 76.7 / 2.0 \\
    Clean fine-tuning & 64.5 / 80.1 / 2.0 & 64.1 / 80.4 / 2.0 \\
    \bottomrule
  \end{tabular}
\end{table}

ASR decreases from 87.5\% to 59.9\% for peer-informed triggers and from 87.7\% to 67.9\% for task-conditioned triggers with target-position filtering.
Clean fine-tuning gives ASR values of 64.5\% and 64.1\%, respectively.
Residual activation remains at the evaluated defense settings.

\section{Conclusion}
\label{sec:conclusion}

We studied backdoor threats in multi-agent VLAs, where agents observe and coordinate with one another.
Mutual observation turns teammate behavior into a trigger channel for a compromised policy.
\method uses these properties through two triggers carried by teammate behavior: a peer-informed trigger carried by collaboration-consistent behavior of a teammate, and a task-conditioned trigger that characterizes security risks associated with ordinary sub-tasks under legitimate task assignments.
Our core mechanism, Articulation Binding, uses matched counterfactual clips and optimizes poisoned demonstrations to improve activation selectivity toward designated teammate articulations.
Kinematic-Temporal Parameterization supplies the motion and timing factors used to construct candidate triggers.
Coordination Drift alters execution timing relative to a teammate, while Dependency Stall delays a stage on which another agent depends.
These payloads connect the victim's target behavior to the temporal dependencies of collaborative tasks.

\paragraph{Ethics statement.}
This study characterizes training-data vulnerabilities in collaborative robot policies to inform defenses.
The attacks redirect robot actions and could disrupt physical collaboration.

{
    \bibliographystyle{named}
    \bibliography{references}
}


\end{document}